\documentclass{article}

     \usepackage[final,nonatbib]{tackling_climate_workshop_style}

\usepackage[utf8]{inputenc}%
\usepackage[T1]{fontenc}%
\usepackage{hyperref}%
\usepackage{url}%
\usepackage{booktabs}%
\usepackage{amsfonts}%
\usepackage{amsmath}%
\usepackage{nicefrac}%
\usepackage{microtype}%
\usepackage{graphicx}%
\usepackage{xcolor}%
\hypersetup{colorlinks=true, linkcolor=blue!50!black, citecolor=blue!50!black,
  urlcolor=blue!50!black}

\ifdefined\pdfobjcompresslevel \pdfobjcompresslevel=0 \fi

\ifdefined\pdfsuppresswarningpagegroup \pdfsuppresswarningpagegroup=1 \fi

\DeclareGraphicsExtensions{.pdf,.png,.jpg}

\title{Same Storm, Two Satellites: Measuring Acquisition Sensitivity in
Learned Tropical Cyclone Intensity Estimates}

\author{%
  \parbox[t]{0.29\linewidth}{\centering\bfseries Shammo Biswas\\ \mdseries BRAC University\\ Dhaka, Bangladesh}
  \And
  \parbox[t]{0.29\linewidth}{\centering\bfseries Md.\ Ashraful Alam\\ \mdseries BRAC University\\ Dhaka, Bangladesh}
  \And
  \parbox[t]{0.29\linewidth}{\centering\bfseries Mohammad Ali Moni\\ \mdseries Charles Sturt University\\ Bathurst, NSW, Australia}
}

\begin{document}

\maketitle

\begin{abstract}
Historical tropical cyclone intensity records span several generations of
geostationary satellite, so a learned estimator applied to them crosses
acquisition regimes whose effect on its predictions is hard to measure.
Overlapping coverage offers a direct route: a storm is routinely imaged by two
spacecraft within one nominal time slot, giving two factual observations that
share a best-track label and a closely matched atmospheric state while differing
in instrument and viewing geometry. On such pairs from HURSAT-B1 a standard
estimator disagrees with itself by roughly 10\,kt, comparable in scale to the
uncertainty discussed for operational intensity estimates and invisible to the
homogenised operational record, which retains one estimate per storm-time; at
both sampled generation transitions it reads newer generations higher. Using
these pairs to audit invariance criteria, we find that common proxies need not
track the measured target: a domain-adversarial objective does not reduce the gap
and increases it on the near-coincident population, and a 23\% reduction in the
gap leaves the domain probe no weaker. A criterion defined on the paired coupling
achieves that reduction, whereas matching or marginal criteria given the
identical pairs recover about a fifth of it. The pair index is available from
the authors on request.
\end{abstract}

\section{Introduction}

Long-term tropical cyclone (TC) intensity trends are read from a record built
across four decades of changing instruments, resolutions and viewing geometries.
That heterogeneity is a first-order problem: apparent trends in operational
best-track intensity divide roughly evenly between a physical component and a
spurious, technology-driven one [1]. Machine learning estimators are now applied
to this imagery and to satellite-derived features [4--6], and unlike a
documented reprocessing algorithm
such as ADT-HURSAT [1, 2], a learned estimator's sensitivity to the observing
system is emergent rather than published, so an instrument transition can be
mistaken for atmospheric change.

Standard out-of-distribution evaluation cannot settle this. It reports how well a
model performs in another domain, not how much its prediction moves for the
\emph{same} instance seen through another acquisition domain, because common
benchmarks do not observe an instance twice [7, 8]. Invariance is judged instead
through substitutes such as held-out-domain accuracy, domain decodability or a
distributional penalty, none of which the data can validate.

\begin{figure}[t]
  \centering
  \includegraphics[width=0.83\linewidth]{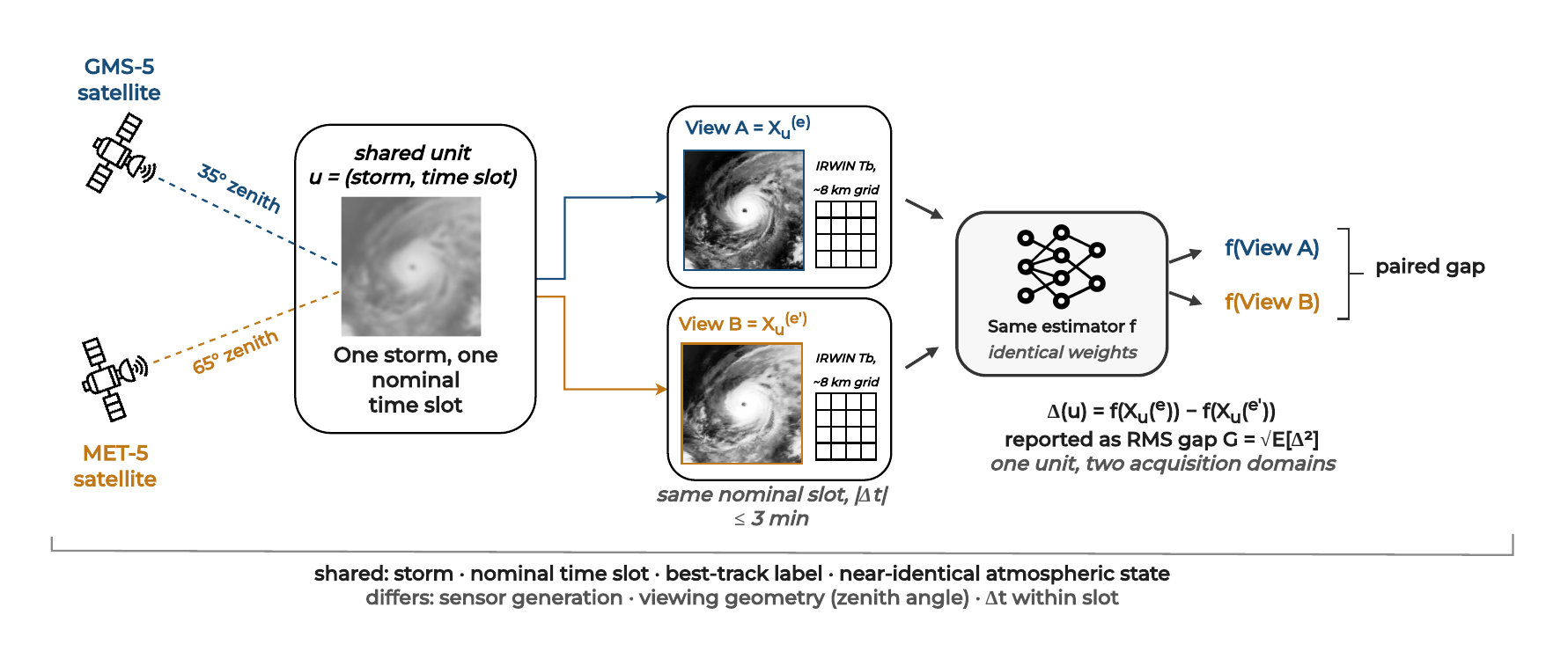}
  \caption{Two satellites observe one storm in one nominal time slot. Storm, slot
  and best-track label are shared; instrument and viewing geometry differ. Their
  two predictions differ by the quantity we measure. Tiles are a real
  near-coincident pair.}
  \label{fig:schem}
\end{figure}

Geostationary coverage overlaps. A storm between two satellite subpoints is
frequently imaged by both within one nominal time slot, giving two factual
observations that share a best-track label and a closely matched atmospheric
state while differing in instrument and viewing geometry
(Figure~\ref{fig:schem}). Collocated observations are long established in remote
sensing for inter-calibration [22], which corrects the radiances; we use them to
audit what a learned estimator does with them, as an observational counterpart
of counterfactual invariance [16, 26] measured on factual rather than
synthesised pairs, and as an audit rather than the training signal of
multi-view learning [27].

Our contributions are of two kinds. \emph{For climate data records:} a
measurement that a standard estimator disagrees with itself by 9.71\,kt across
acquisition systems, invisible in the homogenised record and higher on the
newer generation at both transitions the pairs span; and a pair index, available
on request, for auditing any estimator the same way. \emph{For machine learning:} an
estimand, same-instance acquisition sensitivity; a protocol that makes it
observable; a structural result, that marginal invariance does not identify it;
and a pair-aware objective as a proof of concept that optimising the paired
quantity behaves differently from optimising marginals.

\section{Data and method}

\paragraph{Pairs.} We use HURSAT-B1 v06 [3, 19], a fixed-geometry archive at
about 8\,km, taking IRWIN brightness temperature with fixed rather than per-image
normalisation. A unit is $u = (\text{storm}, \text{nominal timestamp})$, a domain
is sensor generation crossed with viewing-zenith-angle tercile ($|E| = 12$), and
pairs are all combinations of views of a unit. Splits are storm-level, never
frame-level. The headline split trains on 2000--2016 and tests on 1978--1999, the
backcasting direction relevant to historical reconstruction, giving 30{,}730
training and 10{,}048 test pairs over 1{,}081 and 687 storms
(Appendices~\ref{app:data} and~\ref{app:training};
Appendix~\ref{app:examples} shows four pairs as imagery). The two views of a pair are a median of 16\,min apart and only 8.8\%
are exactly simultaneous, so they isolate near-coincident acquisition
disagreement rather than a perfect intervention on instrument identity. We take
the near-coincident subset ($|\Delta t| < 3$\,min; 1{,}044 pairs, 107 storms) as
the headline population and report all pairs alongside it
(Appendix~\ref{app:dt}). As 74\% of that subset is one sensor pair (GMS-5 with
MET-5, 1998--99), Appendix~\ref{app:bias} repeats the analysis without it.

\paragraph{Estimand.} For a unit $u$ observed through domains $e, e'$ and a
predictor $f$,
\begin{equation}
\Delta_f(u; e, e') = f(X_u^{(e)}) - f(X_u^{(e')}), \qquad
G = \sqrt{\mathbb{E}\!\left[\Delta_f^2\right]}.
\end{equation}
Near-coincident views can also differ by residual scene evolution and scan
timing (Appendix~\ref{app:dt}), so $G$ is cross-acquisition disagreement, an
upper bound on the acquisition effect if the two are uncorrelated. We report $G$
in knots as instability, with prediction spread and RMSE alongside it so that
output compression cannot be mistaken for invariance, excluding runs whose
spread falls below 0.85 of the label spread. Comparisons are within seed on
shared storms (paired $t$-tests and 95\% $t$-intervals across seeds;
Appendix~\ref{app:stats}, which also maps each result to its training block).

\paragraph{Marginal criteria do not identify the target.} Two domains can have
identical label-conditional feature distributions and chance-level domain
decodability while every paired unit differs by a constant; a two-line
construction in Appendix~\ref{app:prop} exhibits this, with MMD, CORAL and HSIC
criteria all zero and an optimal probe at chance. Marginal criteria constrain
distributions; the target depends on the coupling between two observations of
the same unit, and the former does not determine the latter. The claim is one
of identification: such criteria can still help, but nothing guarantees it.

\paragraph{A pair-aware criterion.} If the target is distinct from marginal
invariance, an objective with access to the pairing should behave differently
from one without. We test this with the simplest intervention the estimand
suggests, as a diagnostic rather than a mature algorithm. Adding one
scale-invariant term to the risk,
\begin{equation}
\mathcal{L} = \mathcal{L}_{\text{ERM}}
+ \lambda \cdot \frac{\mathbb{E}\!\left[(f(x) - f(x'))^2\right]}
{\operatorname{Var}(f)}, \qquad \lambda = 2,
\end{equation}
penalises the paired difference while normalising by prediction variance to
remove the output-shrinkage incentive; the unnormalised form collapses at every
weight tested (Appendix~\ref{app:collapse}). Pair identity is extra structural
supervision unavailable to standard domain generalisation methods, so we quantify
its value rather than claim an equal-footing win: every paired arm below receives
the \emph{identical} pairs and differs only in the functional (definitions in
Appendix~\ref{app:training}).

\section{Results and discussion}

\paragraph{The measured sensitivity.} A ResNet-18 [17] trained with empirical
risk minimisation (ERM) reaches an RMS paired gap of \textbf{9.71\,kt} on the
near-coincident population. Dvorak, ADT and SATCON estimates carry uncertainties
of roughly this size [23--25], so the comparison is one of order of magnitude.
On cross-satellite pairs the gap grows with the viewing-angle difference, from
4.4 to 13.6\,kt across four bins (Appendix~\ref{app:bias}), as an acquisition
effect should. Widening to all pairs gives 11.69\,kt, since scene evolution adds
to the acquisition effect. The operational product cannot expose this: across all
264{,}588 usable ADT-HURSAT v7b records no storm-time carries more than one
satellite estimate, while 30\% of storms switch satellite mid-life. The overlap
is resolved by selection upstream, so the transitions that remain are exactly
those whose magnitude is unknown.

\begin{figure}[t]
  \centering
  \includegraphics[width=0.86\linewidth]{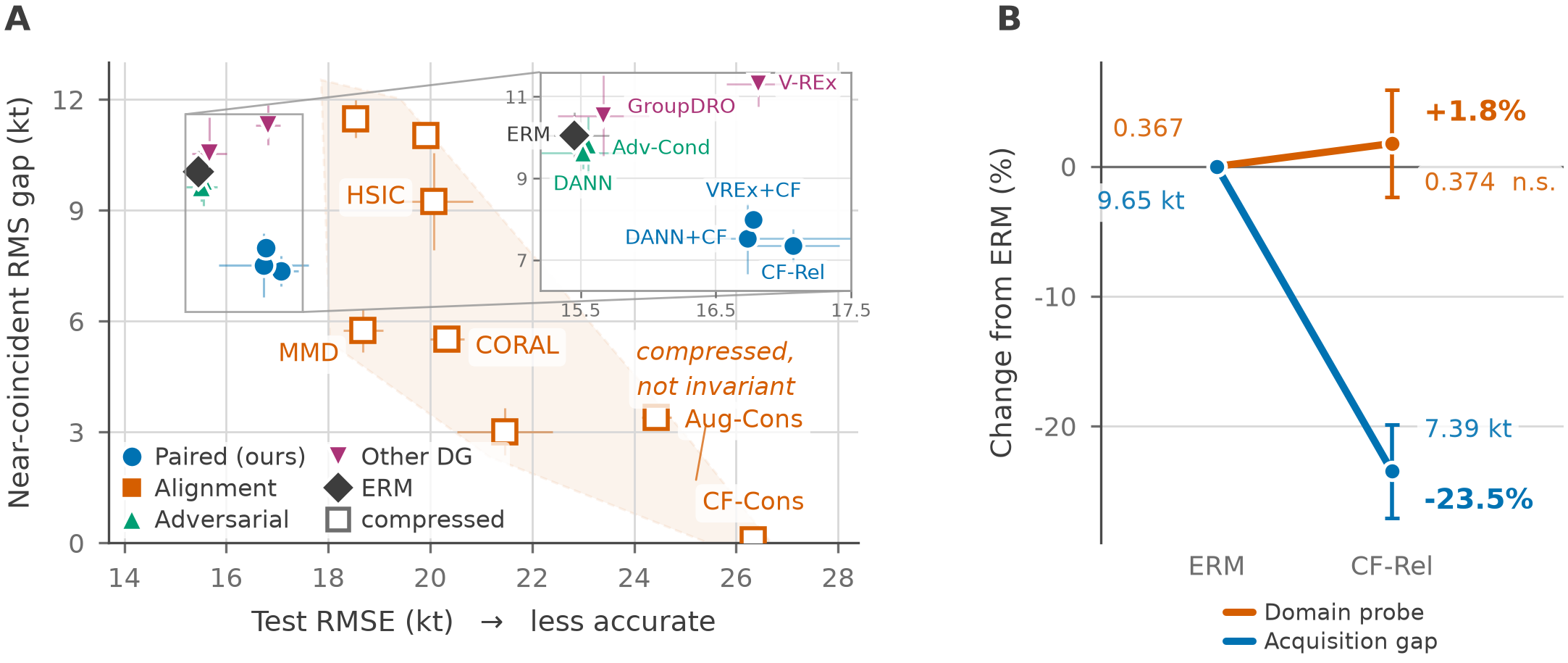}
  \caption{\textbf{(A)} Acquisition sensitivity against accuracy for every
  objective in a 20-epoch perturbed sweep (three seeds each, unscreened;
  Table~\ref{tab:blocks}); IRM [12] falls outside the axes. Open markers have
  prediction spread below 0.85 of ERM's; their shaded hull marks runs that reach
  a small gap by shrinking their predictions. DANN$+$CF pools $\lambda = 1, 2, 3$.
  \textbf{(B)} The target moves and the proxy does not: the gap falls from 9.65
  to 7.39\,kt ($-23.5\%$, $p < 0.001$) while the sensor probe does not weaken
  ($p = 0.46$). Factorial block, six seeds per arm, indexed to ERM (hence
  9.65\,kt, not Table~\ref{tab:main}'s 9.71).}
  \label{fig:results}
\end{figure}

\paragraph{Invariance proxies do not track the target.} Ranked on the raw gap
alone, three distribution-matching objectives [11, 14] appear best, with
prediction spread ratios of 0.63, 0.50 and 0.44; corrected for compression all
three are worse than ERM (Figure~\ref{fig:results}A), a failure we see in four
independent places (Appendix~\ref{app:collapse}). A domain-adversarial objective [10]
does not reduce the gap in any of five settings (Appendix~\ref{app:factorial}),
and on the near-coincident population it significantly increases it
($+0.24$\,kt, $p = 0.0017$; Table~\ref{tab:main}); the effect is small and its
sign is not stable, so we claim only that adversarial matching fails to buy
paired invariance, as the construction above predicts. Probe magnitude is
likewise not calibrated to the target. Within a pair the storm,
time, basin and intensity are shared, so a probe separating the two views reads
only the acquisition domain. \emph{A 23\% reduction in the measured gap produces
no reduction whatever in the probe} (Figure~\ref{fig:results}B): in all three
comparisons, across two training blocks, the gap falls by 23--25\%
at $p < 10^{-4}$ while the probe change is never negative
(Table~\ref{tab:probeblocks}); further probe results agree
(Appendix~\ref{app:probe}).

\begin{table}[t]
  \caption{Clean-archive block, ResNet-18 (Table~\ref{tab:blocks}).
  Near-coincident: $|\Delta t|<3$\,min, 1{,}044 pairs,
  107 storms; all pairs: 10{,}048 pairs, 687 storms. $n$: seeds passing the spread
  screen. ``vs ERM'': mean within-seed difference over those seeds, not the
  gap-column difference (95\% $t$-interval and paired $t$-test across seeds);
  unscreened, CF-Rel's reduction is larger (App.~\ref{app:collapse}).}
  \label{tab:main}
  \centering
  \small
  \setlength{\tabcolsep}{4.5pt}
  \begin{tabular}{llcccll}
    \toprule
    & & & & \multicolumn{2}{c}{near-coincident} & all pairs \\
    \cmidrule(lr){5-6}\cmidrule(lr){7-7}
    method & pair use & $n$/6 & RMSE & gap & vs ERM (kt) & gap \\
    \midrule
    CF-Rel & coupling & 4 & 15.66 & 7.40
      & $-2.25$ \ [$-2.85, -1.64$], $p{=}0.0013$ & 9.07 \\
    MatchDG [9] ($\lambda{=}0.3$) & matching & 6 & 14.87 & 9.22
      & $-0.49$ \ [$-0.78, -0.20$], $p{=}0.0079$ & 11.13 \\
    CORAL-paired & marginal & 6 & 14.76 & 9.37
      & $-0.34$ \ [$-0.73, +0.05$], $p{=}0.074$ & 11.09 \\
    DANN & none & 6 & 15.14 & 9.95
      & $+0.24$ \ [$+0.14, +0.34$], $p{=}0.0017$ & 12.18 \\
    ERM & none & 6 & 15.03 & 9.71 & reference & 11.69 \\
    \bottomrule
  \end{tabular}
\end{table}

\paragraph{Optimising the coupling.} Given the identical pairs, matching and
marginal functionals recover only 22\% and 15\% of the reduction the coupling
functional achieves; the matching criterion improves significantly over ERM
($p = 0.0079$) while the marginal one does not ($p = 0.074$), and the two are
within each other's noise. The coupling criterion takes the near-coincident gap
from 9.71 to 7.40\,kt, a 23\% per-seed reduction, at a cost of $+0.65$\,kt RMSE
or about 4\%: a reliability trade-off rather than a better predictor. This is
the most cautious figure: the two seeds the spread screen removes have the
\emph{smallest} raw gaps, so over all six seeds the reduction is 28.7\%
($p = 0.0006$), and on the gap divided by prediction spread, which needs no
screen, 23.7\% ($p < 10^{-6}$; DANN $+1.3\%$), with matching and marginal
criteria again at a fifth or less; a validation-based screen keeps the same
seeds (Appendix~\ref{app:collapse}). The effect size replicates on
ConvNeXt-V2-T [18] (22.0\% against 23.4\% on ResNet-18), consistent with a
property of the observing system, though with two shared seeds this is a
replication, not evidence from a more accurate estimator. The ordering survives measurement perturbations, a random-storm split
and removal of the dominant sensor pair, and an adversarial term adds nothing in
a $2\times2$ factorial (Appendices~\ref{app:matched}--\ref{app:robust}). The
benefit needs all 1{,}081 paired storms.

\paragraph{Pathway to climate impact.} The users of this work are the groups
that build and reanalyse satellite-based intensity records, and the trend studies
that consume them. The chain is short: the record crosses satellite transitions,
a learned estimator may give acquisition-dependent predictions, and those
introduce discontinuities in a reconstruction that propagate into trend analysis.
Overlapping coverage lets the sensitivity be measured rather than assumed, so a
builder can quantify and report it instead of discarding affected data, as was
necessary near $60^\circ$E in the homogenised record [2], and our criterion
offers a route to reduce it at a 4\% RMSE cost. The RMS gap is unsigned and
implies no trend by itself; a trend inherits systematic offsets at transitions,
and at both generation transitions the pairs span ERM reads the newer generation
higher ($+2.2$ and $+1.1$\,kt, 95\% intervals above zero; Appendix~\ref{app:prop}), the
sign of a spurious upward component. We do not claim a published trend is
biased; that needs a reconstruction we have not run.
The
protocol needs only overlapping observations of a shared latent instance with a
shared label, so it transfers to overlapping swaths and co-located sensors.

\section{Conclusion}

The pairs are near-coincident rather than perfect interventions, the
near-coincident subset rests largely on one sensor pair, and the overlap
population is not representative of the archive, so the estimand is scoped to it
and we report both populations (Appendices~\ref{app:bias}
and~\ref{app:limits}). Within these bounds, naturally paired observations make a
quantity usually approached through proxies directly measurable, and large
enough to matter for the historical record. Common proxies need not track it, for a structural
reason: they constrain distributions while the target depends on the coupling
between paired observations. Estimators built on multi-instrument climate records
should measure and report this sensitivity, and optimise it where pairs exist.

\begin{ack}
We thank NOAA NCEI for maintaining and openly distributing HURSAT-B1,
ADT-HURSAT and IBTrACS, and the reviewers and area chair for comments that
improved this paper. This research was funded by BRAC University's RSGI 2025
research grant and was conducted at the Computer Vision and Intelligent Systems
(CVIS) Lab, Department of Computer Science and Engineering, BRAC University.
\end{ack}

\section*{References}

\small

[1] Kossin, J.P., Knapp, K.R., Olander, T.L.\ \& Velden, C.S.\ (2020) Global
increase in major tropical cyclone exceedance probability over the past four
decades. {\it Proceedings of the National Academy of Sciences} {\bf
117}(22):11975--11980.

[2] Kossin, J.P., Olander, T.L.\ \& Knapp, K.R.\ (2013) Trend analysis with a new
global record of tropical cyclone intensity. {\it Journal of Climate} {\bf
26}(24):9960--9976.

[3] Knapp, K.R.\ \& Kossin, J.P.\ (2007) New global tropical cyclone data set
from ISCCP B1 geostationary satellite observations. {\it Journal of Applied
Remote Sensing} {\bf 1}:013505.

[4] Zhuo, J.-Y.\ \& Tan, Z.-M.\ (2021) Physics-augmented deep learning to improve
tropical cyclone intensity and size estimation from satellite imagery. {\it
Monthly Weather Review} {\bf 149}(7):2097--2113.

[5] Wimmers, A., Velden, C.\ \& Cossuth, J.H.\ (2019) Using deep learning to
estimate tropical cyclone intensity from satellite passive microwave imagery.
{\it Monthly Weather Review} {\bf 147}(6):2261--2282.

[6] Olander, T.L., Wimmers, A., Velden, C.S.\ \& Kossin, J.P.\ (2021)
Investigation of machine learning using satellite-based Advanced Dvorak Technique
analysis parameters to estimate tropical cyclone intensity. {\it Weather and
Forecasting} {\bf 36}(6):2161--2186.

[7] Gulrajani, I.\ \& Lopez-Paz, D.\ (2021) In search of lost domain
generalization. In {\it International Conference on Learning Representations}.

[8] Koh, P.W.\ et al.\ (2021) WILDS: A benchmark of in-the-wild distribution
shifts. In {\it Proceedings of the 38th International Conference on Machine
Learning}, PMLR 139:5637--5664.

[9] Mahajan, D., Tople, S.\ \& Sharma, A.\ (2021) Domain generalization using
causal matching. In {\it Proceedings of the 38th International Conference on
Machine Learning}, PMLR 139:7313--7324.

[10] Ganin, Y.\ et al.\ (2016) Domain-adversarial training of neural networks.
{\it Journal of Machine Learning Research} {\bf 17}(59):1--35.

[11] Sun, B.\ \& Saenko, K.\ (2016) Deep CORAL: Correlation alignment for deep
domain adaptation. In {\it ECCV 2016 Workshops}, pp.\ 443--450.

[12] Arjovsky, M., Bottou, L., Gulrajani, I.\ \& Lopez-Paz, D.\ (2019) Invariant
risk minimization. {\it arXiv:1907.02893}.

[13] Krueger, D.\ et al.\ (2021) Out-of-distribution generalization via risk
extrapolation (REx). In {\it Proceedings of the 38th International Conference on
Machine Learning}, PMLR 139:5815--5826.

[14] Li, Y., Gong, M., Tian, X., Liu, T.\ \& Tao, D.\ (2018) Domain
generalization via conditional invariant representations. In {\it Proceedings of
the AAAI Conference on Artificial Intelligence} {\bf 32}(1):3579--3587.

[15] Zhu, Z., Shahtalebi, S.\ \& Rudzicz, F.\ (2022) OOD-Probe: A neural
interpretation of out-of-domain generalization. {\it arXiv:2208.12352}.

[16] Quinzan, F., Casolo, C., Muandet, K., Luo, Y.\ \& Kilbertus, N.\ (2024)
Learning counterfactually invariant predictors. {\it Transactions on Machine
Learning Research}.

[17] He, K., Zhang, X., Ren, S.\ \& Sun, J.\ (2016) Deep residual learning for
image recognition. In {\it Proceedings of the IEEE Conference on Computer Vision
and Pattern Recognition}, pp.\ 770--778.

[18] Woo, S.\ et al.\ (2023) ConvNeXt V2: Co-designing and scaling ConvNets with
masked autoencoders. In {\it Proceedings of the IEEE/CVF Conference on Computer
Vision and Pattern Recognition}, pp.\ 16133--16142.

[19] Knapp, K.R.\ \& Kossin, J.P.\ (2017) Hurricane Satellite (HURSAT) from
International Satellite Cloud Climatology Project (ISCCP) B1, Version 6. NOAA
National Centers for Environmental Information. DOI 10.7289/V55X274D.

[20] Knapp, K.R., Kruk, M.C., Levinson, D.H., Diamond, H.J.\ \& Neumann, C.J.\
(2010) The International Best Track Archive for Climate Stewardship (IBTrACS):
unifying tropical cyclone best track data. {\it Bulletin of the American
Meteorological Society} {\bf 91}(3):363--376.

[21] Gahtan, J., Knapp, K.R., Schreck, C.J., Diamond, H.J., Kossin, J.P.\ \&
Kruk, M.C.\ (2024) International Best Track Archive for Climate Stewardship
(IBTrACS) Project, Version 4 (v04r01). NOAA National Centers for Environmental
Information. DOI 10.25921/82ty-9e16.

[22] Chander, G., Hewison, T.J., Fox, N., Wu, X., Xiong, X.\ \& Blackwell, W.J.\
(2013) Overview of intercalibration of satellite instruments. {\it IEEE
Transactions on Geoscience and Remote Sensing} {\bf 51}(3):1056--1080.

[23] Torn, R.D.\ \& Snyder, C.\ (2012) Uncertainty of tropical cyclone best-track
information. {\it Weather and Forecasting} {\bf 27}(3):715--729.

[24] Olander, T.L.\ \& Velden, C.S.\ (2019) The Advanced Dvorak Technique (ADT)
for estimating tropical cyclone intensity: update and new capabilities. {\it
Weather and Forecasting} {\bf 34}(4):905--922.

[25] Velden, C.S.\ \& Herndon, D.\ (2020) A consensus approach for estimating
tropical cyclone intensity from meteorological satellites: SATCON. {\it Weather
and Forecasting} {\bf 35}(4):1645--1662.

[26] Veitch, V., D'Amour, A., Yadlowsky, S.\ \& Eisenstein, J.\ (2021)
Counterfactual invariance to spurious correlations in text classification. In
{\it Advances in Neural Information Processing Systems} {\bf 34}.

[27] Xu, C., Tao, D.\ \& Xu, C.\ (2013) A survey on multi-view learning.
{\it arXiv:1304.5634}.

\normalsize
\newpage
\appendix

\section*{Supplementary material}

\section{Data, preprocessing, and pair construction}
\label{app:data}

\paragraph{Input.} IRWIN brightness temperature (10.2--11.2\,$\mu$m), a
$224\times224$ centre crop of the native $301\times301$ grid at 0.07$^\circ$/px,
with no \emph{additional} resizing or interpolation, since resampling leaves a
spatial-frequency signature that is itself an acquisition cue. Normalisation is
fixed at $(\mathrm{BT} - 250)/40$ rather than per-image, because per-image
standardisation folds each sensor's own brightness-temperature distribution into
the input. IRWIN is stored as packed 16-bit integers with a scale and offset; we unpack it
directly rather than through a general-purpose array library, for roughly a
600$\times$ speedup, and pin the unpacking against a reference implementation in
the test suite. Missing data are recorded rather than silently filled, since the
missing fraction varies by sensor and is itself a potential acquisition cue.
Labels are the IBTrACS [20, 21] US-agency one-minute maximum sustained wind,
which is NHC
for the North Atlantic and eastern North Pacific and JTWC elsewhere; frames are
kept at 34\,kt and above.

\paragraph{Domains.} A domain is sensor generation crossed with
viewing-zenith-angle tercile, giving $|E| = 12$ as four imager generations
crossed with three angle bands. The realised tercile edges are 3--34$^\circ$,
35--54$^\circ$ and 55--80$^\circ$, fitted on the training split only, and
generation membership for every frame is carried in the pair index.
Generations are grouped by
imager technology rather than by operator or launch date. Schemes at 21 and
approximately 100 domains are available for a $|E|$ sensitivity ablation.
GOE-9 and GOES9 are aliased, being the same spacecraft under
two archive spellings, which would otherwise split into two spurious domains.

\paragraph{Pairs.} Pairs are all $\binom{k}{2}$ combinations of views of a unit
$u = (\text{storm}, \text{nominal timestamp})$, sorted for determinism. About
0.5\% of storm-times carry three simultaneous views; retaining only the first two
would bias toward whichever satellite sorts first, so all combinations are kept.
The HURSAT filename convention encodes storm ID, timestamp, viewing zenith angle,
satellite and best-track wind, so domains are recoverable without opening a
netCDF. Splits are storm-level throughout.

\section{Training details}
\label{app:training}

\paragraph{Model.} ResNet-18 (11\,M parameters) with a single linear head
(512~$\rightarrow$~1), no hidden layer and no dropout. Backbones are trained from
scratch.

\paragraph{Why a small backbone.} The estimand is a property of the observing
system surfaced through a predictor: it asks how far a given estimator's output
moves when the same storm is seen through another acquisition system. It is not a
claim about the best achievable intensity estimate, and a larger backbone does
not make the paired observations more informative. What the design does require
is replication: a $2\times2$ factorial, six seeds per cell, a collapse screen
that discards runs, and weight sweeps for three objectives. ConvNeXt-V2-T costs
about 124 minutes per run against ResNet-18's 11, so running that design on it
would have cost roughly eight times the compute, beyond what one consumer card
allows. We therefore fix a small, standard backbone for the main study and verify
on a modern one that the conclusion is not an artefact of it
(Appendix~\ref{app:robust}).

\paragraph{Optimisation.} AdamW at a learning rate of $3\times10^{-4}$ with
weight decay $10^{-4}$, a one-cycle schedule with 25\% warm-up, gradient-norm
clipping at 5.0, and bfloat16 autocast. Batch size is 256 for ResNet-18, reduced
per backbone to fit memory (96 for ConvNeXt-V2-T, 24 for the largest transformer
tested). Headline runs train for 40 epochs, sweeps for 20 and exploratory runs
for 15. We restore the checkpoint with the
best validation RMSE, where validation is 15\% of training-era storms held out at
storm level. Learning rate, batch size and warm-up fraction take a single value
across every run in the study, so no method received per-method tuning; the only
tuned hyperparameter is MatchDG's weight, below.

\paragraph{Objective and target.} Huber loss with $\delta = 10$\,kt on wind in
knots. The target is \emph{not} normalised, so $\delta$ is physically meaningful
and sits at roughly the operational uncertainty scale.

\paragraph{Augmentation.} Rotation by multiples of 90$^\circ$ and horizontal
flips, on the training split only. There are deliberately \emph{no} random crops,
blurs or resizes: each alters spatial-frequency content, which is one of the
acquisition cues being measured, so augmenting with them would confound the
treatment with the augmentation.

\paragraph{MatchDG.} NT-Xent over \emph{observed} matches, temperature 0.1,
symmetric. The two-phase match-refinement of the original method is not used,
because our pairing is observed rather than inferred; this gives MatchDG its best
case rather than a handicap, since the matches it would otherwise have to learn
are supplied exactly. The weight was chosen by sweep: $\lambda = 1$ collapses on
all four seeds (prediction spread 0.53, RMSE 25.7), while $\lambda = 0.1$ and
$\lambda = 0.3$ both train cleanly (0.98 and 0.97); we report $\lambda = 0.3$.

\paragraph{Comparison objectives.} Every objective shares the backbone, head
and schedule, and every penalty is auto-calibrated (Appendix~\ref{app:collapse}). For a
batch of pairs $\{(x_i, x_i')\}_{i=1}^{B}$ write $z_i = \varphi(x_i)$ and
$z_i' = \varphi(x_i')$ for the $d = 512$-dimensional pooled backbone features.
\emph{CF-Rel} (coupling) is Eq.~(2) with batch estimates,
$\tfrac{1}{B}\sum_i \big(f(x_i) - f(x_i')\big)^2 / \operatorname{Var}_B(f)$,
where $\operatorname{Var}_B$ is the variance over all $2B$ predictions in the
pair batch (both views), clamped below at $10^{-3}$.
\emph{CORAL-paired} (marginal) is the CORAL penalty [11] between the two sides of
the same pairs, $\tfrac{1}{d^2}\lVert C - C' \rVert_F^2$, with $C$ and $C'$ the
feature covariances of $\{z_i\}$ and $\{z_i'\}$; the constant differs from the
$1/(4d^2)$ of [11] and is absorbed by the auto-calibrated weight.
\emph{MMD-paired} (marginal) is the kernel two-sample statistic between the same
two sides,
\begin{equation*}
\widehat{\mathrm{MMD}}^2 = \tfrac{1}{B^2}\textstyle\sum_{i,j} k(z_i, z_j)
+ \tfrac{1}{B^2}\sum_{i,j} k(z_i', z_j') - \tfrac{2}{B^2}\sum_{i,j} k(z_i, z_j').
\end{equation*}
with a linear kernel $k(z, z') = z^\top z'$, so that it reduces to
$\lVert \bar z - \bar z' \rVert^2$, the squared distance between the two
feature means. Both marginal penalties are unchanged by any permutation of the second views
within the batch, so they use the pairs only to define two samples; this is
what ``marginal'' pair use means in Tables~\ref{tab:main} and~\ref{tab:matched}.
\emph{MatchDG} (matching) uses each observed pair as the positive in a
contrastive loss on $z$, as above, and so uses the pairing on representations
but not on predictions. \emph{DANN} [10] attaches a discriminator
($512 \rightarrow 256$, ReLU, $\rightarrow 12$) to the pooled features of the
main training batch through a gradient-reversal layer, trained with
cross-entropy on the 12-class acquisition-domain code of Section~2 (generation
$\times$ zenith-angle tercile) jointly with the backbone under the same AdamW
optimiser. Its weight is auto-calibrated like the other penalties: off for the
three warm-up epochs, then ramped in. \emph{DANN$+$CF} applies the adversary to
the main batch and the CF-Rel term to the pair batch, each calibrated
separately. The unpaired distribution-matching objectives of
Figure~\ref{fig:results}A and Section~3 are distinct from the paired ones: the
conditional MMD objective there also uses a linear mean embedding, and only the
HSIC objectives use a Gaussian kernel, with bandwidth set per batch by the
median heuristic.

\paragraph{Definitions.} The prediction-spread ratio is the population standard
deviation of test predictions divided by that of the test labels, screened at
0.85. Figure~\ref{fig:results}A is the one exception: its open markers take
spread relative to ERM's mean prediction spread in the same sweep. Intervals on
differences between methods are 95\% $t$-intervals across seeds; a
storm-clustered bootstrap is used only for the single-model intervals of
Appendices~\ref{app:prop} and~\ref{app:bias} (Appendix~\ref{app:stats}).

\paragraph{Compute.} The study runs on a single consumer GPU (RTX 4080 SUPER,
16\,GB) under PyTorch 2.6 with CUDA 12.4, and the complete set of experiments
totals under 100 GPU-hours. The protocol needs an overlap archive and a desktop
machine, not a cluster.

\paragraph{Provenance and licensing.} HURSAT-B1 v06 and ADT-HURSAT v7b are NOAA
NCEI products; the ADT-HURSAT figures in Section~3 come from all 4{,}852 storm
history files, retaining records with a parseable timestamp and a wind estimate.
Best-track labels are from IBTrACS. All three are US Government works distributed
by NCEI without use restrictions; NCEI publishes a use statement rather than a
standard licence identifier, so we reproduce its terms from the dataset landing
pages alongside the pair index rather than paraphrase them here.

\section{Simultaneity and window sensitivity}
\label{app:dt}

\begin{figure}[h]
  \centering
  \includegraphics[width=0.60\linewidth]{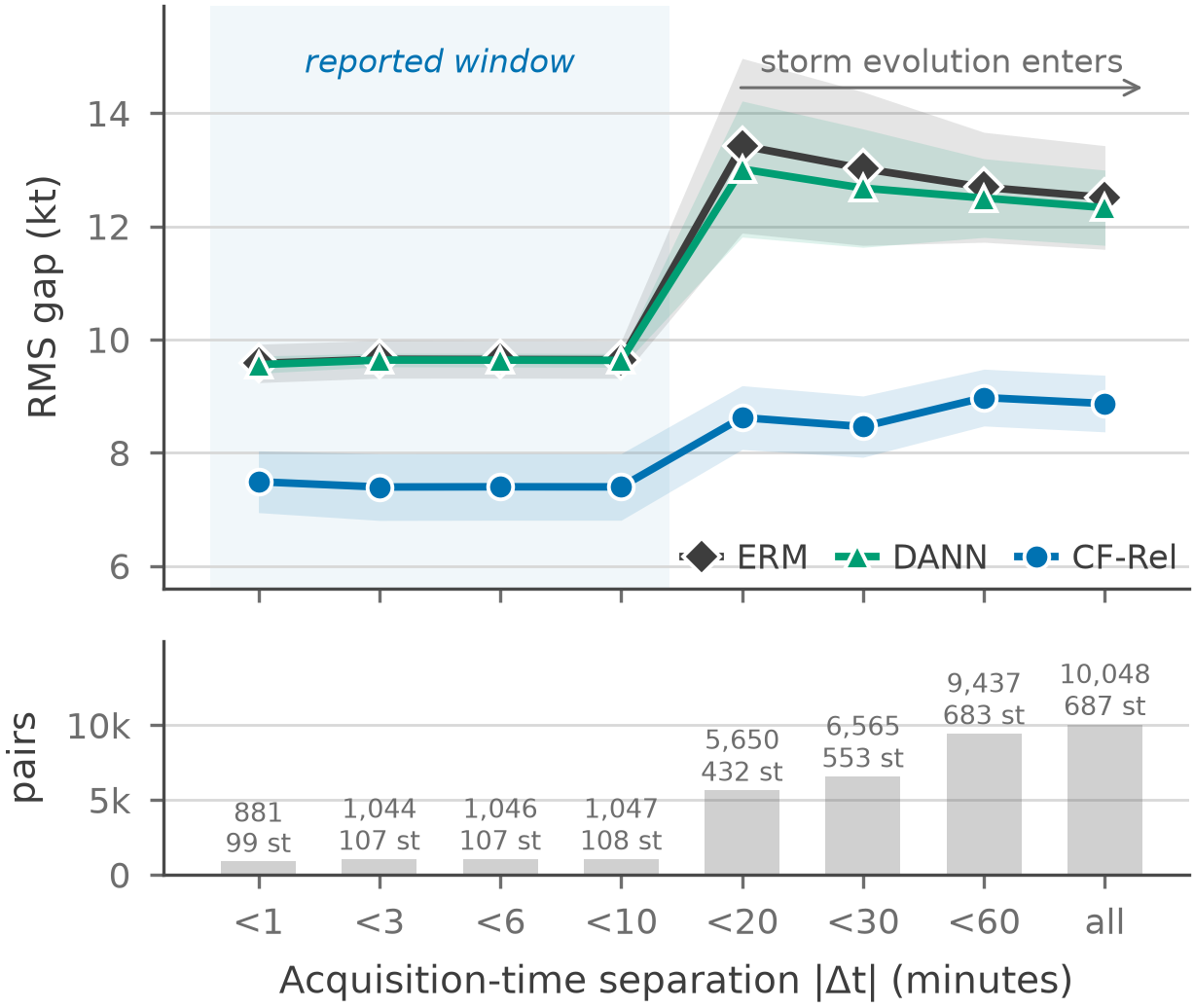}
  \caption{The result does not depend on where the coincidence window is drawn.
  Inside the reported window the gap is flat for every method; beyond about ten
  minutes the storm evolves between views and the gap rises for all of them.
  Perturbed factorial block (Table~\ref{tab:blocks}); bands are $\pm1$ s.d.\
  over six seeds.}
  \label{fig:s1}
\end{figure}

Median $|\Delta t|$ within a pair is 16\,min (mean 23.6, maximum 152); 8.8\% are
exactly simultaneous, and each frame spans a 30-minute scan window. A linear
extrapolation to $\Delta t \rightarrow 0$ failed, producing negative slopes for
ERM and DANN, which is impossible for scene evolution. The cause is that
$\Delta t$ is confounded with sensor pair: median $|\Delta t|$ by pair ranges
from 0\,min (GMS-5 with MET-5) to 30\,min (GMS-5 with GOE-9), with a between-pair
standard deviation of 14.4\,min. We therefore use the tight-window restriction
rather than extrapolation. The effect is stable across $<$1, $<$3, $<$6 and
$<$10 minute windows, all with $p < 10^{-4}$ for CF-Rel against ERM in the
factorial block (Figure~\ref{fig:s1}, Table~\ref{tab:windows}).

\begin{table}[h]
  \caption{Near-coincident subsets by threshold.}
  \label{tab:windows}
  \centering
  \small
  \begin{tabular}{lccc}
    \toprule
    $|\Delta t|$ threshold & pairs & storms & pairs/storm \\
    \midrule
    $<$ 1 min & 881 & 99 & 8.9 \\
    $<$ 3 min & 1{,}044 & 107 & 9.8 \\
    $<$ 6 min & 1{,}046 & 107 & 9.8 \\
    $<$ 10 min & 1{,}047 & 108 & 9.7 \\
    all & 10{,}048 & 687 & 14.6 \\
    \bottomrule
  \end{tabular}
\end{table}

\paragraph{What $\Delta t$ measures.} HURSAT records for each frame the time of
the actual observation (HHMMSS; Appendix~\ref{app:repro}), and $\Delta t$ is the
difference between the two recorded times. Each frame comes from a scan of about
30 minutes, so the moment at which the storm itself was imaged can differ from
the recorded time by part of that window, depending on the storm's position and
each instrument's scan pattern. The window $|\Delta t| < 3$\,min therefore bounds
the separation of the recorded times rather than of the storm-region scans, and
any evolution within it is part of what $G$ contains (Section~2). Within the
reported window the gap does not depend on $|\Delta t|$ (Figure~\ref{fig:s1}),
and on GMS-5 with MET-5, whose median recorded separation is zero, ERM's gap
(9.76\,kt) matches that on the remaining near-coincident pairs (9.55\,kt;
Appendix~\ref{app:bias}).

\paragraph{Composition.} The near-coincident population used in
Table~\ref{tab:main} spans 1979--2000 at
intensities of 35--155\,kt (median 55), with basin composition WP 40.6\%,
SI 38.7\%, NI 10.3\%, NA 4.4\%, EP 3.9\%, SP 2.0\%. This inverts the mix of the
paired population as a whole (EP 34.9\%, NA 31.6\%, WP 11.4\%, SI 4.2\%), because
near-simultaneity is a property of particular satellite pairings and those sit in
particular basins. Most of it comes from a single sensor pair, GMS-5 with
MET-5 (772 of 1{,}044 pairs, 60 of 107 storms, all 1998--99;
Appendix~\ref{app:bias}). The subset is
therefore a different population rather than a cleaner slice of the same one,
which is why we report both rather than substituting one for the other.

\section{Statistical protocol}
\label{app:stats}

\paragraph{Unit of comparison.} Each run yields predictions for every test
pair, and $G$ is computed per seed over the pairs of the stated population. Two
arms are compared within seed: for each seed both arms share, the difference in
$G$ is taken over the same pairs and storms, and the reported difference is the
mean of these per-seed differences over the shared, screen-surviving seeds. This
is why the ``vs ERM'' column of Table~\ref{tab:main} is not the difference of its
gap columns, whose ERM entry averages all six seeds.

\paragraph{Between-method tests and intervals.} Every $p$-value for a
difference between methods is a two-sided paired $t$-test across seeds on the
per-seed differences, and every bracketed interval on such a difference
(Tables~\ref{tab:main} and~\ref{tab:matched}, Appendices~\ref{app:factorial}
and~\ref{app:robust}) is the matching 95\% $t$-interval. The unit of replication
is therefore the training seed, and both quantities account for seed-to-seed
variance. Pairing matters here: on the same three seeds an unpaired pooled test
gives $p = 0.18$ where the paired test gives $p = 0.002$, because seed-to-seed
variation dominates the between-method difference and cancels under pairing.
Comparisons with $p > 0.05$, such as CORAL-paired against ERM in
Table~\ref{tab:main} and matching against marginal criteria, are reported as
unresolved rather than as evidence of no effect.

\paragraph{Other tests.} The factorial coefficients of
Appendix~\ref{app:factorial} come from an ordinary least-squares regression of
$\log G$ on $A$, $P$ and $A{:}P$ over the 24 runs; Table~\ref{tab:probe} reports
correlation $p$-values and Table~\ref{tab:bias} Kolmogorov--Smirnov tests.

\paragraph{Storm-clustered bootstrap.} Used only for single-model quantities on
a subpopulation: the transition offsets of Appendix~\ref{app:prop} and the
coverage intervals of Appendix~\ref{app:bias}. It draws 2{,}000 resamples of
storms, each carrying all of its pairs, resampled jointly across seeds with the
seed set held fixed; a transition offset is called significant when its 95\%
interval excludes zero. Pairs arrive in storm blocks (up to 106 per storm,
mean 14.6, median 11; one storm contributes 45 of the 1{,}044 near-coincident
pairs), so the effective sample size is nearer 687 storms than
10{,}048 pairs, and in the near-coincident population nearer 107 storms than
1{,}044 pairs, so storm-level uncertainty on a single model is wide; comparisons
between models are within seed and on the same storms, which is why they
resolve.

\paragraph{Training blocks.} Every number in the paper comes from one of the
training blocks in Table~\ref{tab:blocks}. Blocks share the protocol of
Appendix~\ref{app:training} and differ in archive condition, backbone, epochs
and seeds, so gaps should be compared within a block rather than across blocks.
Some blocks share baseline runs: the ERM and DANN runs of probe block I
(seeds 0--7) also serve as the baselines of the equal-information table, and the
factorial block's ERM and DANN runs are its seeds 0--5. ERM's all-pairs gap, for
example, is 11.69\,kt in the clean block, 12.31\,kt over probe block I's eight
seeds and 12.51\,kt in the factorial block, and its near-coincident gap is 9.71\,kt in the clean block
(Table~\ref{tab:main}) and 9.65\,kt in the factorial block
(Figure~\ref{fig:results}B).

\begin{table}[h]
  \caption{Training blocks and where each is reported. ResNet-18, backcasting
  split and 40 epochs unless stated. Seeds are per arm, with screen survivors
  where fewer than were run. ``Perturbed'' is the controlled measurement
  perturbation of Appendix~\ref{app:matched}.}
  \label{tab:blocks}
  \centering
  \small
  \begin{tabular}{lll l}
    \toprule
    block & archive & seeds per arm & reported in \\
    \midrule
    clean (headline) & clean & 6 (CF-Rel 4, DANN$+$CF 4)
      & Table~\ref{tab:main}; Apps.~\ref{app:prop}, \ref{app:collapse}, \ref{app:bias}, \ref{app:examples} \\
    probe block I & perturbed & ERM, DANN, DANN$+$CF 8
      & Tables~\ref{tab:probeblocks}, \ref{tab:matched} (ERM, DANN) \\
    equal-information & perturbed & paired arms, MatchDG 4
      & Table~\ref{tab:matched} \\
    factorial (probe II) & perturbed & 6
      & Figs.~\ref{fig:results}B, \ref{fig:s1}; Tables~\ref{tab:factorial}, \ref{tab:probeblocks} \\
    objective sweep, 20 epochs & perturbed & 3, unscreened
      & Fig.~\ref{fig:results}A \\
    pair efficiency & perturbed & 6 per budget
      & Table~\ref{tab:efficiency}; Fig.~\ref{fig:s4} \\
    random-storm split & perturbed & 3, unscreened & App.~\ref{app:robust} \\
    ConvNeXt-V2-T, 20 epochs & perturbed & CF-Rel 3; others 2
      & Table~\ref{tab:backbone} \\
    \bottomrule
  \end{tabular}
\end{table}

\section{Marginal invariance does not identify the paired target}
\label{app:prop}

\paragraph{Construction.} Let $A$ be uniform on $\{-c/2, +c/2\}$, independent of
$Y$, and let the representations of the same unit under two domains be
$\varphi(X_0) = (Y, A)$ and $\varphi(X_1) = (Y, -A)$, with predictor
$f(y,a) = y + a$. Since $A$ and $-A$ are identically distributed and independent
of $Y$, we have $\varphi(X_0) \mid Y \overset{d}{=} \varphi(X_1) \mid Y$, and
hence also equality of the marginals. Therefore MMD, conditional MMD, CORAL [11]
and appropriate HSIC criteria [14] all evaluate to zero, and an optimal domain classifier
operating on either representation performs at chance. Yet for every paired unit
$|f(X_0) - f(X_1)| = |2A| = c$.

\paragraph{Corollary.} Without paired observations or additional structural
causal assumptions, distributional marginals alone do not identify same-unit
acquisition sensitivity, the empirical counterpart of the identification
conditions studied for counterfactually invariant prediction [16]. Note also that the signed mean gap is zero in this
construction, which independently requires the headline metric to be absolute or
squared. Empirically the signed mean is only 14--18\% of the RMS gap in our data,
because positive and negative sensor-pair effects cancel, and switching to the
signed mean reverses the ranking of the domain-adversarial baseline. We therefore
report RMS as instability and retain the signed mean only as a separate
directional-bias quantity, on which the adversarial objective does improve (1.62
against 2.18 for ERM) while leaving instability untouched. This is exactly what
the construction predicts for a criterion acting on distributions rather than on
the coupling.

\paragraph{Signed offsets at generation transitions.} Cancellation in the
pooled signed mean says nothing about the offset at any single instrument
transition, which is what a record reconstructed across that transition
inherits. The test pairs span two transitions: from generation 1, the early
spin-scan imagers (SMS-2, GOES-1--5, GMS-1--2, Meteosat-2), to generation 2,
the late spin-scan imagers (GOES-6--7, GMS-3--5, Meteosat-3--4); and from
generation 2 to generation 3, the GOES-8-series Imager and Meteosat-5--7.
Orienting every cross-generation pair as newer minus older generation,
Table~\ref{tab:transitions} gives ERM's mean signed difference over all test
pairs (clean block, six seeds) with storm-clustered 95\% intervals
(Appendix~\ref{app:stats}). Both intervals exclude zero: at both transitions the
estimator reads the newer generation higher. A step of this sign at each
instrument change would add a spurious upward component to a reconstructed
intensity series. How much it moves a trend depends on the reconstruction and on
how the record is weighted across transitions, which we have not evaluated, so
we report the sign and size of the offsets rather than a trend effect.

\begin{table}[h]
  \caption{Signed ERM offset at each generation transition, newer minus older
  generation. Clean block, six seeds, all test pairs; storm-clustered bootstrap
  95\% intervals.}
  \label{tab:transitions}
  \centering
  \small
  \begin{tabular}{lccc}
    \toprule
    transition & ERM offset (kt) & 95\% interval & pairs / storms \\
    \midrule
    generation 1 $\rightarrow$ 2 & $+2.21$ & $[+0.89, +3.65]$ & 1{,}063 / 69 \\
    generation 2 $\rightarrow$ 3 & $+1.09$ & $[+0.38, +1.81]$ & 2{,}282 / 165 \\
    \bottomrule
  \end{tabular}
\end{table}

\section{Output compression as a recurring failure mode}
\label{app:collapse}

Any penalty on the paired difference can be reduced by shrinking the output, so
we screen every run on the ratio of prediction standard deviation to label
standard deviation, excluding runs below 0.85. Four independent instances occur
in this study. Plain unnormalised paired consistency collapses at every weight
tested: at $\lambda = 1$ it predicts 54--55\,kt for every storm (SD ratio 0.004)
and at $\lambda = 0.01$ the SD ratio is 0.061, so the scale-invariant form is
required rather than stylistic. Untuned MatchDG [9] collapsed on all four seeds at
$\lambda = 1$ (SD ratio 0.41--0.75, RMSE 22.6--27.9). The HSIC, MMD and CORAL
family reaches SD ratios of 0.63, 0.50 and 0.44 while appearing best on the raw
gap. One pair-efficiency seed collapsed at 50 storms (SD ratio 0.424). IRM [12] and
V-REx [13] are included in the sweep of Figure~\ref{fig:results}A and are not
collapse-screened out, but neither improves on ERM.

On the clean archive, four of eighteen paired-method runs were excluded:
CF-Rel seeds 0 and 4 (SD ratios 0.803 and 0.750) and
DANN+CF seeds 4 and 5 (0.789 and 0.836). The same runs are excluded
under both
evaluation populations, since the screen is computed on prediction spread rather
than on the gap. The failure rate is higher on clean data than under injected
perturbation, consistent with the acquisition signal being weaker relative to the
penalty. The practical recommendation is to monitor prediction spread during
training and reject runs below roughly 0.85 of the label spread.

\paragraph{The headline does not depend on the screen.} Table~\ref{tab:screen}
recomputes CF-Rel's clean near-coincident reduction at every threshold. The
stricter the screen, the smaller the reported effect, so the 7.40\,kt of
Table~\ref{tab:main} is the most cautious figure. The excluded runs show why:
CF-Rel seeds 0 and 4 have the smallest raw gaps of the six (6.38 and 5.58\,kt,
against 6.96--7.62\,kt for the kept seeds), because compression shrinks the gap
along with the predictions. Over all six seeds CF-Rel's near-coincident gap is
6.93\,kt, a reduction of 28.7\% ($p = 0.0006$).

\begin{table}[h]
  \caption{Sensitivity of the headline reduction to the spread threshold. Clean
  block, near-coincident population, CF-Rel against ERM within seed.}
  \label{tab:screen}
  \centering
  \small
  \begin{tabular}{lcc}
    \toprule
    spread threshold & CF-Rel seeds kept & gap reduction vs ERM \\
    \midrule
    none & 6 & $-28.7\%$ \\
    0.75 & 5 & $-26.0\%$ \\
    0.80 & 5 & $-26.0\%$ \\
    0.85 (used) & 4 & $-23.3\%$ \\
    0.90 & 4 & $-23.3\%$ \\
    \bottomrule
  \end{tabular}
\end{table}

\paragraph{A screen-free metric.} Dividing each run's gap by its prediction
standard deviation removes the compression incentive without discarding any run.
On this metric the two excluded seeds sit with the kept ones; CF-Rel reduces the
normalised gap by 23.7\% over all six seeds ($p < 10^{-6}$), DANN changes it by
$+1.3\%$, and MatchDG and CORAL-paired recover 20\% and 16\% of CF-Rel's
reduction, matching the ordering of Table~\ref{tab:main}.

\paragraph{What the screen uses.} The screen reads only the standard deviation
of a run's test predictions. Its denominator, the label standard deviation of
the test set (25.24\,kt), is one constant shared by every run, so no per-run
label information, error or gap enters selection. Computed instead on the
validation storms of Appendix~\ref{app:training} at the same threshold, the
screen keeps exactly the same CF-Rel seeds (1, 2, 3 and 5) for
Table~\ref{tab:main} and agrees on every CF-Rel run in every block. Validation
spread runs about 0.05 below test spread for every method, so at an unadjusted
threshold it would also remove some DANN$+$CF runs from other blocks; we
therefore keep the single test-spread rule throughout and report the validation
check alongside it.

Penalty weights across all objectives are auto-calibrated rather than hand-set:
the median penalty and risk are measured during the final warm-up epoch and the
scale fixed so that every objective contributes the same share of the loss at
$\lambda = 1$, with a clamp at 50$\times$ median to block transient explosions.
Hand-picked weights were wrong by one to three orders of magnitude in both
directions.

\section{Equal-information comparison under controlled perturbation}
\label{app:matched}

Table~\ref{tab:matched} reports the matched-information sweep under controlled
measurement perturbations. All paired arms receive the identical pairs; only the
functional differs. Perturbations (blur, radiometric noise,
brightness-temperature quantisation) are applied by sensor generation rather than
by year, since a year-based rule matches zero training frames under the backcast
split and silently produces an inert control; a guard aborts if fewer than 2\% of
training frames match. These are controlled measurement perturbations rather than
known shortcuts, since they also remove predictive information.

\begin{table}[h]
  \caption{Equal-information comparison under controlled perturbation,
  ResNet-18 (Table~\ref{tab:blocks}). Paired arms and MatchDG use seeds 0--3,
  none screened out; ERM and DANN use seeds 0--7 from probe block I;
  differences against ERM use the shared seeds 0--3. Spread is relative to
  ERM's. Evaluation population is all 10{,}048 test pairs.}
  \label{tab:matched}
  \centering
  \small
  \begin{tabular}{llcccc}
    \toprule
    method & functional & $n$ & RMSE (kt) & spread vs ERM & RMS gap (kt) \\
    \midrule
    DANN+CF & paired $+$ adversarial & 4 & 15.76 & 0.98 & 9.06 \\
    CF-Rel ($\lambda = 1$) & paired coupling & 4 & 14.97 & 0.99 & 9.88 \\
    CORAL-paired & marginal & 4 & 14.83 & 1.00 & 10.77 \\
    MatchDG ($\lambda = 0.3$) & contrastive matching & 4 & 15.05 & 1.01 & 11.39 \\
    MMD-paired & marginal & 4 & 15.08 & 1.00 & 11.76 \\
    ERM & none & 8 & 15.30 & 1.00 & 12.31 \\
    DANN & marginal & 8 & 15.33 & 1.01 & 12.37 \\
    \bottomrule
  \end{tabular}
\end{table}

Within-seed differences: DANN+CF $-$ MatchDG $= -2.34$\,kt
(CI $[-3.56, -1.11]$, $p = 0.009$); CF-Rel $-$ MatchDG
$= -1.52$\,kt (CI $[-2.20, -0.84]$, $p = 0.006$); DANN+CF $-$
CORAL-paired $= -1.71$\,kt (CI $[-2.58, -0.84]$, $p = 0.008$);
CF-Rel $-$ CORAL-paired $= -0.89$\,kt (CI
$[-1.77, -0.01]$, $p = 0.049$); CORAL-paired $-$ ERM $=
-1.70$\,kt ($p = 0.039$); MMD-paired $-$ ERM $= -0.70$\,kt
($p = 0.35$). ERM's near-coincident gap is 9.71\,kt both clean and perturbed, so
the controlled perturbation never inflated the baseline.

\section{Factorial decomposition of the adversarial term}
\label{app:factorial}

Six matched seeds per cell, with $\log G$ as response (Table~\ref{tab:factorial}).

\begin{table}[h]
  \caption{$2\times2$ factorial over adversarial (A) and paired (P) terms
  (factorial block, perturbed archive; Table~\ref{tab:blocks}). Evaluation
  population is all test pairs.}
  \label{tab:factorial}
  \centering
  \small
  \begin{tabular}{cclccc}
    \toprule
    A & P & objective & $n$ & RMSE (kt) & RMS gap (kt) \\
    \midrule
    0 & 0 & ERM & 6 & 15.33 & 12.51 \\
    1 & 0 & DANN & 6 & 15.29 & 12.33 \\
    0 & 1 & CF-Rel & 6 & 15.85 & 8.87 \\
    1 & 1 & DANN+CF & 6 & 15.88 & 9.03 \\
    \bottomrule
  \end{tabular}
\end{table}

Fitting $\log G = \beta_0 + \beta_A A + \beta_P P + \beta_{AP} A{:}P$ by
ordinary least squares over the 24 runs gives
$\beta_P = -0.343$ ($p < 0.0001$), $\beta_A = -0.013$ ($p = 0.71$), and
$\beta_{AP} = +0.032$ ($p = 0.54$). The independent-multiplicative prediction is
8.74 against an observed 9.03, so the composite is marginally worse than
independent rather than synergistic, and DANN+CF $-$
CF-Rel $= +0.16$\,kt (95\% $t$-interval $[-0.56, +0.88]$, $p = 0.59$). We
therefore report the paired term alone as the intervention. Relatedly, the
domain-adversarial objective fails to reduce instability in all five settings
tested: $+0.06$\,kt under backcast with perturbation ($n = 8$, $p = 0.88$),
$-0.18$\,kt in the factorial, $+0.49$\,kt on clean data across all pairs
($n = 6$, $p = 0.062$),
$+0.55$\,kt on the random-storm split, and $+0.24$\,kt on clean near-coincident
pairs, where it is significantly worse than ERM ($p = 0.0017$). The
near-coincident population is the only one in which the effect resolves as
significant, consistent with scene evolution in the wider population adding
variance that masks it.

\section{Probe protocol and portability}
\label{app:probe}

Probes are fitted on PCA-64 of the features (99.9\% variance retained, reducing
fit time from 111\,s to 0.1\,s), with PCA fitted on the probe's training fold
only, stratified by label and storm-disjoint, following the probing protocol of
[15]. Features are standardised and
classified either by multinomial logistic regression or by a single 256-unit
hidden layer, scored as balanced accuracy against a 20-draw permutation null
computed on the same storm splits as the observed statistic.

\begin{table}[h]
  \caption{The probe does not fall when the target does. Paired within-seed
  changes relative to ERM: three comparisons on two training blocks (I and II;
  Table~\ref{tab:blocks}), which share their ERM runs for seeds 0--5, with an
  identical probe protocol.}
  \label{tab:probeblocks}
  \centering
  \small
  \begin{tabular}{llccccc}
    \toprule
    training block & arm & $n$ & probe $\Delta$ & $p$ & gap $\Delta$ & $p$ \\
    \midrule
    I  & DANN+CF     & 7 & $+0.014$ & 0.036 & $-24.5\%$ & $2\times10^{-5}$ \\
    II & DANN+CF     & 6 & $+0.013$ & 0.091 & $-22.9\%$ & $6\times10^{-5}$ \\
    II & CF-Rel & 6 & $+0.006$ & 0.46  & $-23.4\%$ & $3\times10^{-5}$ \\
    \bottomrule
  \end{tabular}
\end{table}

Blocks I and II are separate sweeps under the same protocol, but the
factorial block's ERM and DANN runs are seeds 0--5 of block I, so the three
comparisons share their baseline and are not independent replications; they
differ in the paired arm's runs. The gap reduction is large and highly
significant in every cell. The probe change
is positive in every cell, so it never falls, but reaches significance in only
one of three. We therefore claim only that a 23\% reduction in the target
produces no reduction in the proxy, which every cell supports, and treat the
significant increase as a secondary observation.
Table~\ref{tab:probe} gives the agreement by scope.

\begin{table}[h]
  \caption{Probe-to-gap agreement across comparison scopes.}
  \label{tab:probe}
  \centering
  \small
  \begin{tabular}{ll}
    \toprule
    comparison scope & result \\
    \midrule
    within fixed architecture and perturbation family & $r = +0.83$, $p = 8\times10^{-5}$, $n = 16$ \\
    across perturbation families & slope 4.9 (noise) vs 20.4 (blur) kt per unit probe \\
    quantisation & no probe response ($+0.004$) despite a real effect \\
    across architectures & $r = -0.86$, $n = 4$ (underpowered) \\
    across methods & $r = +0.42$, $p = 0.23$, $n = 10$ (underpowered) \\
    \bottomrule
  \end{tabular}
\end{table}

We lead on the first three rows, which are positive demonstrations. The last two
are underpowered nulls and we do not treat them as evidence of absence; they are
reported for completeness with $n$ stated.

\section{Overlap structure and selection bias}
\label{app:bias}

\begin{figure}[h]
  \centering
  \includegraphics[width=\linewidth]{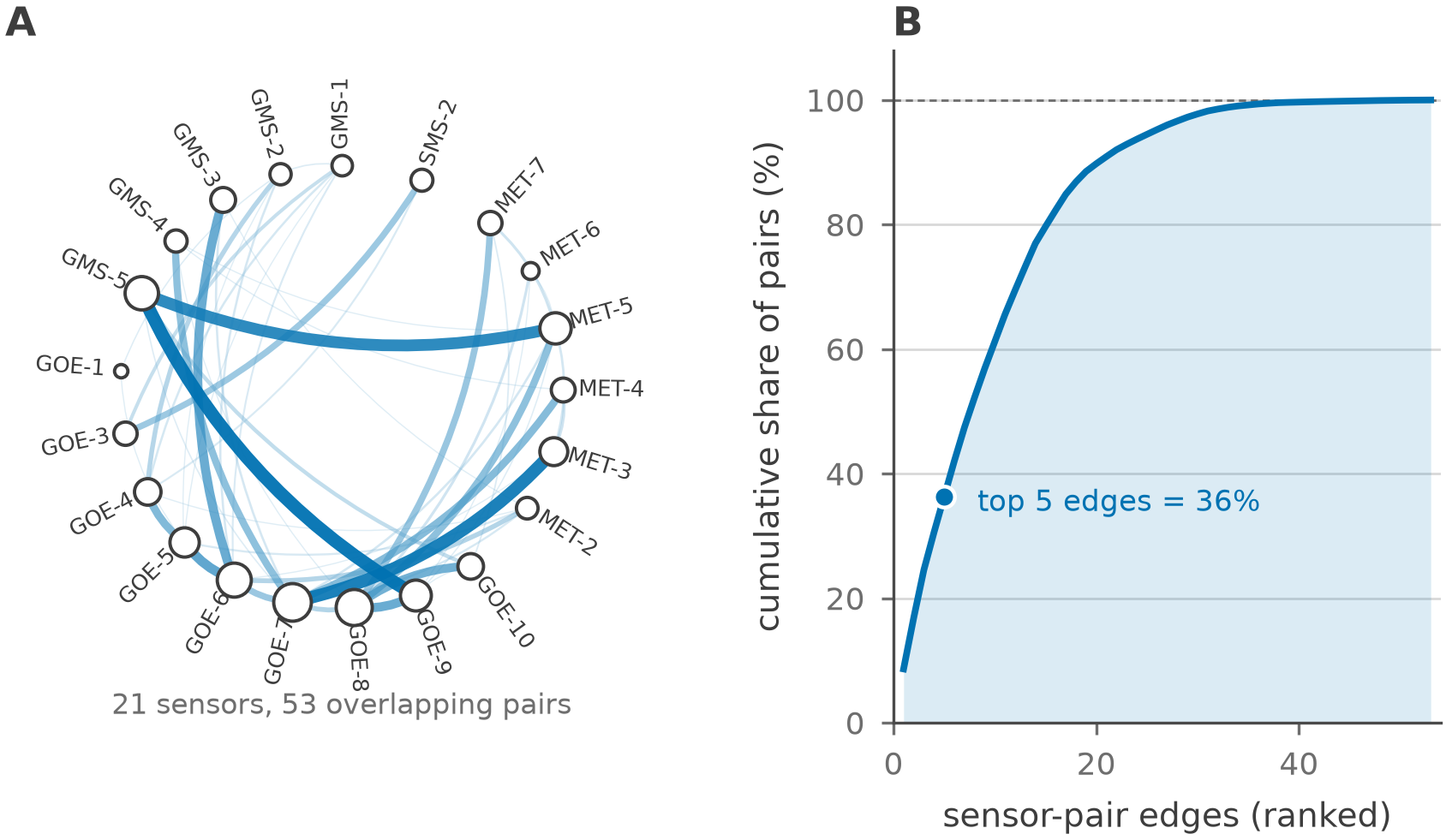}
  \caption{Across all test pairs, sensor overlap is broad rather than a single
  dominant edge. \textbf{(A)} Overlap graph for the held-out era, node area
  proportional to paired frames contributed. \textbf{(B)} Cumulative share by
  ranked edge. The near-coincident subset is concentrated on one edge (text).}
  \label{fig:s2}
\end{figure}

The test set contains 53 distinct sensor-pair edges over 10{,}048 pairs. The
largest single edge (GMS-5 with GOE-9) accounts for 8.6\% and the top five for
36.3\%, so no single instrument pairing dominates the all-pairs measurement. By
generation
pair, 29.2\% fall within the second spin-stabilised generation and 22.7\% span
generations two and three (Figure~\ref{fig:s2}).

\begin{figure}[h]
  \centering
  \includegraphics[width=\linewidth]{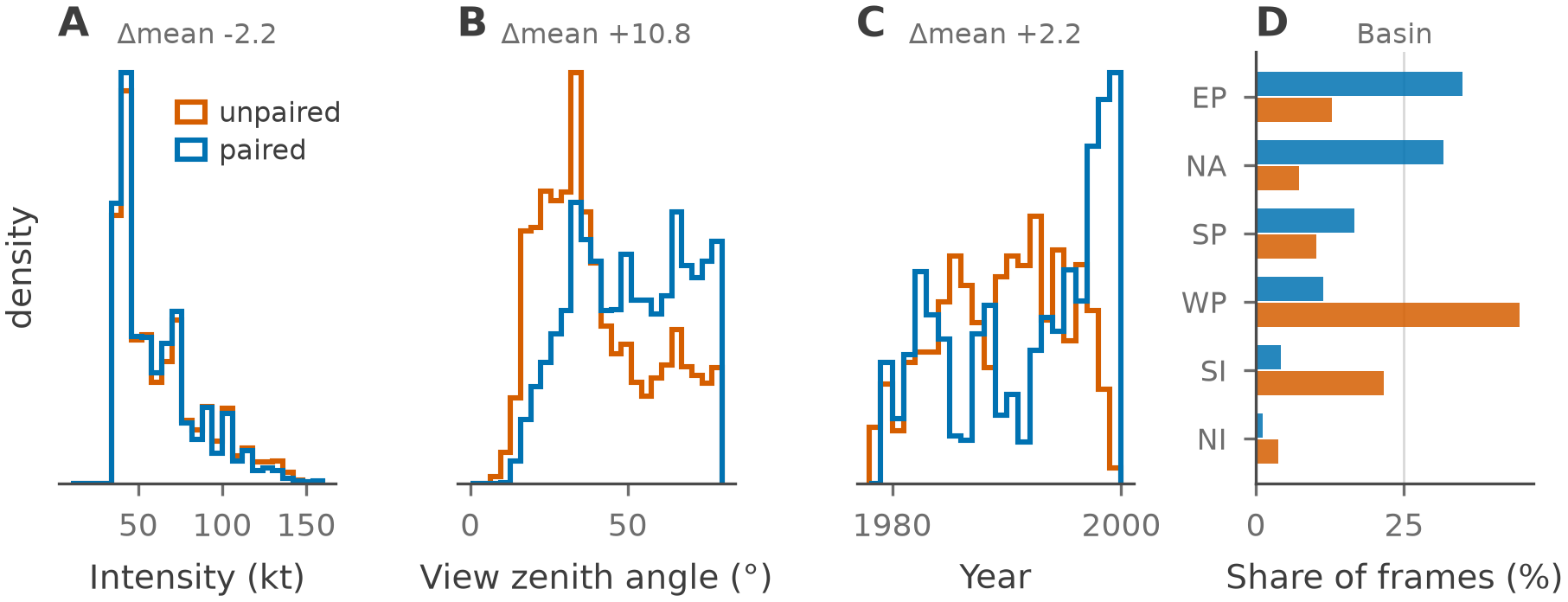}
  \caption{What the paired subpopulation is, and is not, representative of.
  Intensity and year are close; view-zenith angle and basin are not, because
  overlap happens at the edges of both sensors' disks.}
  \label{fig:s3}
\end{figure}

Paired frames constitute 44.2\% of the test set and are not representative of it
(Figure~\ref{fig:s3}, Table~\ref{tab:bias}). Basin composition (paired against unpaired, \% of frames)
is EP 34.9/12.8, NA 31.6/7.3, WP 11.4/44.5, SI 4.2/21.5: overlap sits at coverage
edges. The estimand is scoped to the overlap population accordingly.

\begin{table}[h]
  \caption{Paired against unpaired test frames.}
  \label{tab:bias}
  \centering
  \small
  \begin{tabular}{lccc}
    \toprule
    covariate & paired & unpaired & KS $p$ \\
    \midrule
    wind (kt) & 60.9 & 63.1 & $9\times10^{-14}$ \\
    viewing zenith angle (deg) & 50.8 & 40.0 & $\approx 0$ \\
    year & 1991.3 & 1989.1 & $\approx 0$ \\
    \bottomrule
  \end{tabular}
\end{table}

\paragraph{The near-coincident subset rests on one edge.} Unlike the full
paired population, the near-coincident subset is concentrated: 772 of its
1{,}044 pairs (74\%) and 60 of its 107 storms come from GMS-5 with MET-5, all in
1998--99. The pair index makes this visible, and four checks bear on what it
implies. First, ERM's gap is the same on this edge as on the remaining
near-coincident pairs (9.76 against 9.55\,kt), so the headline is not a property
of one instrument pairing. Second, the reduction holds without it: within
seed, CF-Rel reduces the gap by 15.7\% on the other cross-satellite
near-coincident pairs (storm-clustered 95\% interval $[-26\%, -5\%]$) and by
21.5\% on all pairs once GMS-5 with MET-5 is removed ($[-27\%, -17\%]$).
Third, 50 near-coincident pairs are archive artefacts rather than two
instruments. Fifteen are one file ingested twice, with a gap of zero.
Thirty-five are single 1983 GOES scans delivered by two ISCCP processing centres
(NOAA and UW-SSEC) with matching calibration but different navigation, which
displaces the storm by a median 55\,km between versions; ERM disagrees by
18\,kt on them and CF-Rel leaves this unchanged, as expected of a geolocation
difference rather than an acquisition effect. They are retained in the headline
population, where they dilute CF-Rel's reduction, and flagged in the pair
index. On the remaining 994 cross-satellite near-coincident pairs (92 storms)
ERM's gap is 9.36\,kt and CF-Rel's 6.81\,kt, a within-seed reduction of 26\%
($p = 0.0007$). Fourth, on those cross-satellite pairs the gap
grows with viewing geometry: binned by $|\Delta\mathrm{VZA}|$ into $[0, 15)$,
$[15, 30)$, $[30, 45)$ and $[45, 90]^\circ$ (152, 266, 337 and 239 pairs), ERM's
gap rises from 4.4 to 6.2, 9.4 and 13.6\,kt, and CF-Rel reduces it in every bin.
A dose-response in an acquisition variable is what an acquisition effect
predicts and what residual scene evolution does not. All figures in
this paragraph use ERM seeds 0--5 and CF-Rel seeds 1, 2, 3 and 5. The basin and
instrument coverage of the headline population nonetheless remains narrow,
which Appendix~\ref{app:limits} records as a limitation.

\section{Robustness and pair efficiency}
\label{app:robust}

\paragraph{Random-storm split.} On an in-domain split with pair indices rebuilt
per seed (perturbed archive, 40 epochs, no spread screen), the
paired-plus-adversarial arm DANN$+$CF improves on ERM by $-1.89$\,kt (95\%
$t$-interval $[-1.96, -1.81]$, $p = 0.0001$, $n = 3$), with per-seed
differences of $-1.88$, $-1.92$ and $-1.86$. Absolute gaps are lower than under the backcast split (8.84
against 12.51 for ERM), as expected when train and test share an era.

\paragraph{Backbone.} The effect replicates on a modern backbone.
Table~\ref{tab:backbone} repeats the comparison on ConvNeXt-V2-T under the
same 20-epoch perturbed condition and on the same near-coincident population.
Paired on the two shared seeds, the coupling criterion reduces the gap from 10.06
to 7.85\,kt, a 22.0\% reduction against the 23.4\% it achieves on ResNet-18, at
an equivalent prediction spread. Its three seeds give gaps of 8.32, 7.38 and
8.08\,kt at spreads of 0.940, 0.939 and 0.946, so no run approaches the screen.
The effect size is therefore nearly identical across an 11\,M-parameter residual
network and a modern masked-autoencoder-pretrained ConvNet, consistent with
acquisition sensitivity being largely a property of the observing system rather
than of a particular architecture. The scope of this check is limited: two
shared seeds, 20 epochs, the perturbed condition, and a backbone that here is
no more accurate than ResNet-18 (ERM RMSE 15.42 against 15.30--15.33\,kt in the
perturbed ResNet-18 blocks). It is a replication of the effect size, not
evidence from a substantially more accurate estimator, which we leave to future
work. Two further observations follow. The
domain-adversarial objective again fails to move the gap, a third independent
population in which it does nothing. And the paired-plus-adversarial composite
lands 0.29\,kt from the paired term alone, inside the noise that the ResNet-18
factorial predicted, so that conclusion held on an architecture it never saw.

\begin{table}[h]
  \caption{ConvNeXt-V2-T, 20 epochs, perturbed condition, near-coincident
  population. CF-Rel has three seeds and the other arms two, because the
  pre-existing backbone block ran two; the paired comparison against ERM uses the
  two shared seeds and gives $-2.21$\,kt.}
  \label{tab:backbone}
  \centering
  \small
  \begin{tabular}{lcccc}
    \toprule
    arm & $n$ & RMS gap (kt) & RMSE (kt) & spread ratio \\
    \midrule
    CF-Rel  & 3 & $7.92 \pm 0.49$ & 15.46 & 0.94 \\
    DANN+CF & 2 & $8.14 \pm 0.03$ & 15.46 & 0.95 \\
    ERM     & 2 & $10.06 \pm 0.70$ & 15.42 & 0.93 \\
    DANN    & 2 & $10.10 \pm 0.87$ & 15.29 & 0.92 \\
    \bottomrule
  \end{tabular}
\end{table}

Backbones use a single-channel stem for CNNs, with RGB filters summed when
pretrained, while vision transformers retain a three-channel patch embedding with
the input replicated. Per-backbone batch caps charge the pair batch against the
memory budget, since a pair step holds one main and two pair images: on
ConvNeXt-V2-T the main batch drops from 256 to 48 and the pair batch from 64 to
24.

\paragraph{Pair efficiency.} Six seeds per cell, collapse-screened.

\begin{table}[h]
  \caption{Benefit as a function of the number of paired storms available
  (pair-efficiency block, Table~\ref{tab:blocks}; the full-budget row is the
  DANN$+$CF cell of Table~\ref{tab:factorial}). Evaluation population is all
  test pairs; $\pm$ are standard errors over the
  surviving seeds. Every row is collapse-screened at a prediction-spread ratio of
  0.85.}
  \label{tab:efficiency}
  \centering
  \small
  \begin{tabular}{lcccc}
    \toprule
    paired storms & $n$ & RMSE (kt) & RMS gap (kt) & \% of full benefit \\
    \midrule
    10 & 5 & 15.30 & $10.84 \pm 0.39$ & 45 \\
    25 & 6 & 14.92 & $10.85 \pm 0.17$ & 45 \\
    50 & 5 & 14.87 & $10.79 \pm 0.20$ & 46 \\
    100 & 6 & 14.95 & $10.72 \pm 0.17$ & 48 \\
    250 & 6 & 15.24 & $10.39 \pm 0.21$ & 58 \\
    all 1{,}081 & 6 & 15.88 & $9.03 \pm 0.16$ & 100 \\
    \bottomrule
  \end{tabular}
\end{table}

\begin{figure}[h]
  \centering
  \includegraphics[width=0.58\linewidth]{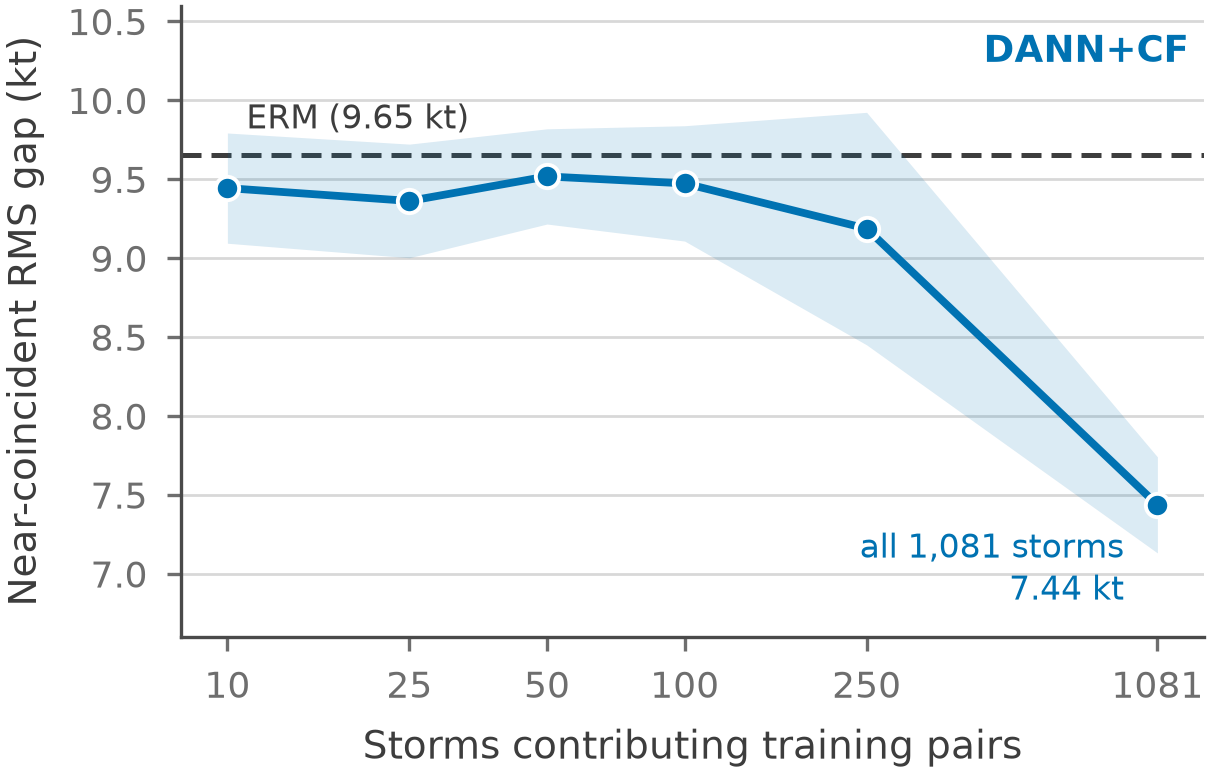}
  \caption{Pair efficiency on the near-coincident population. The gap is flat
  within noise from 10 to 250 storms and falls only when all paired training
  storms are used. Bands are $\pm1$ s.d.\ over six seeds, dashed line ERM. This
  sweep uses the paired-plus-adversarial arm, the only objective it was run with;
  see Table~\ref{tab:factorial}.}
  \label{fig:s4}
\end{figure}

On the headline near-coincident population the gap is flat within noise from 10
to 250 storms and the reduction appears only when all 1{,}081 paired training
storms are used (Figure~\ref{fig:s4}). The benefit therefore tracks the total
number of pairs rather than storm diversity, and \textbf{we do not claim that a
small pair budget suffices}. The apparent partial benefit in
Table~\ref{tab:efficiency} is an artefact of the all-pairs population, in which
scene evolution contributes a component that is reduced cheaply; on the
population we actually interpret it does not appear. One further caveat: the
subsample seed and the model seed take the same value in this sweep, so those two
variance sources are confounded.

\paragraph{Post-hoc correction.} Projecting the pair-estimated nuisance subspace
out of frozen ERM features, using both plain PCA of the paired feature difference
and the generalised eigenproblem, changes RMSE and gap by less than 1\%. Of 512
directions, 83 carry nuisance at eigenvalue above 0.5, so the nuisance is not low
rank and training-time regularisation is necessary rather than optional.

\section{Further limitations}
\label{app:limits}

Beyond the limitations stated in the main text: the protocol is demonstrated
on a single archive, though it requires only overlapping observations of a
shared latent instance. The near-coincident population rests largely on one
sensor pair in two years (Appendix~\ref{app:bias}); the gap and its reduction
persist without that pair, but basin and instrument coverage remain narrow, and
a held-out-sensor split is not tested; the random-storm direction is. The second
backbone matches rather than exceeds ResNet-18's accuracy, so whether a
substantially more accurate estimator shows the same sensitivity is open. The
climate consequence is shown as the sign and size of offsets at generation
transitions (Appendix~\ref{app:prop}), not as a reconstructed trend. Pair
identity is additional structural supervision, which we quantify rather than
defend away, and the paired criterion needs the full pair set
(Appendix~\ref{app:robust}). Best-track labels are partly Dvorak-derived, which
does not affect the paired estimator, since both views share the identical label
and it cancels in the difference, but does limit absolute-accuracy claims.
$\Delta t$ is confounded with sensor pair, so we use a tight window rather than
extrapolation, and the recorded-time window does not fix the moment each scan
crossed the storm (Appendix~\ref{app:dt}). Binned, the gap rises steadily with
$|\Delta\mathrm{VZA}|$ (Appendix~\ref{app:bias}), but pair-level rank
correlations do not separate a parallax form from a linear one
($|\Delta \tan(\mathrm{VZA})|$ against $|\Delta \mathrm{VZA}|$, Spearman $\rho$
0.181 against 0.158), so we do not claim a specific parallax mechanism.

\section{Example pairs}
\label{app:examples}

\begin{figure}[h]
  \centering
  \includegraphics[width=\linewidth]{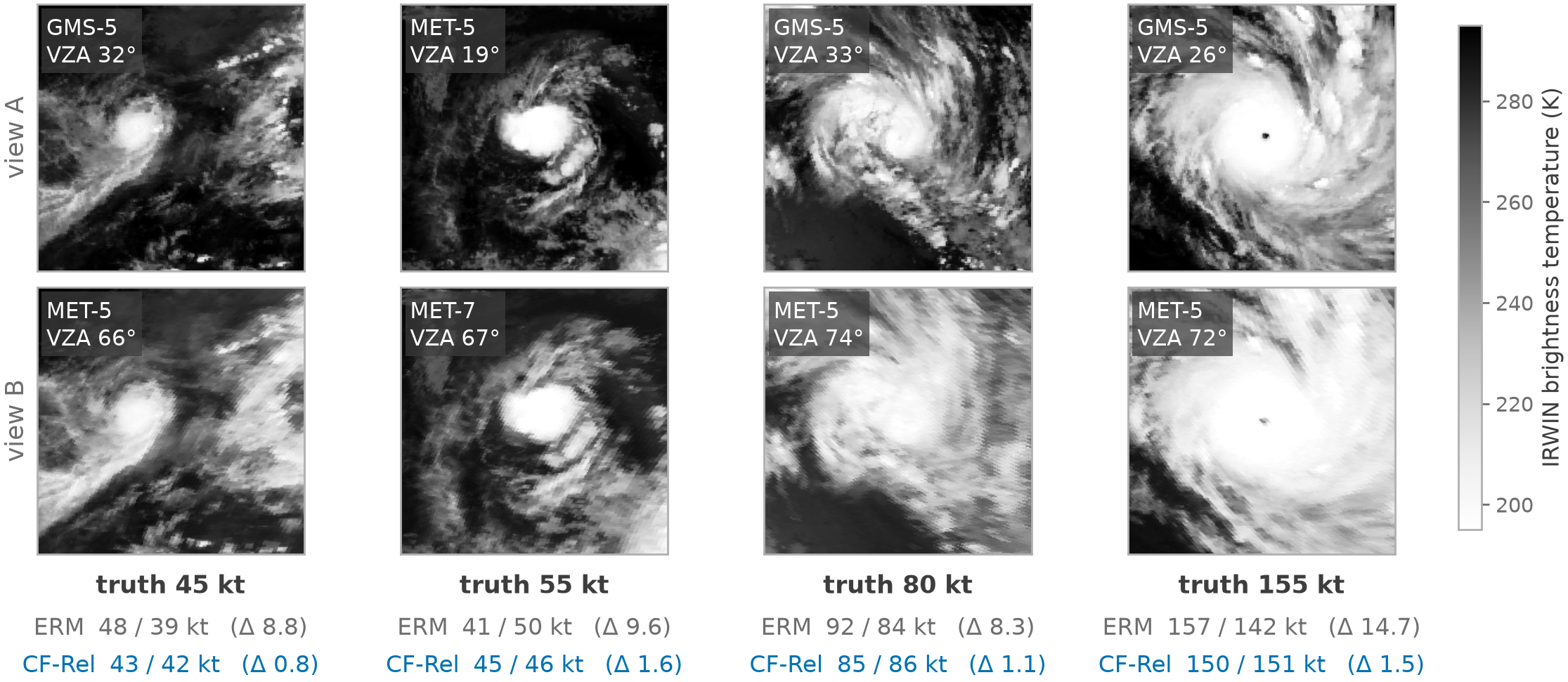}
  \caption{The premise, and the effect, on four storms. Each column is one storm
  at one nominal synoptic time viewed by two sensors less than three minutes
  apart, so the scene is near-fixed and the acquisition differs. ERM's estimate
  moves by 8.3--14.7\,kt between the two views; the paired criterion's moves by
  0.8--1.6\,kt.}
  \label{fig:examples}
\end{figure}

\begin{figure}[h]
  \centering
  \includegraphics[width=0.42\linewidth]{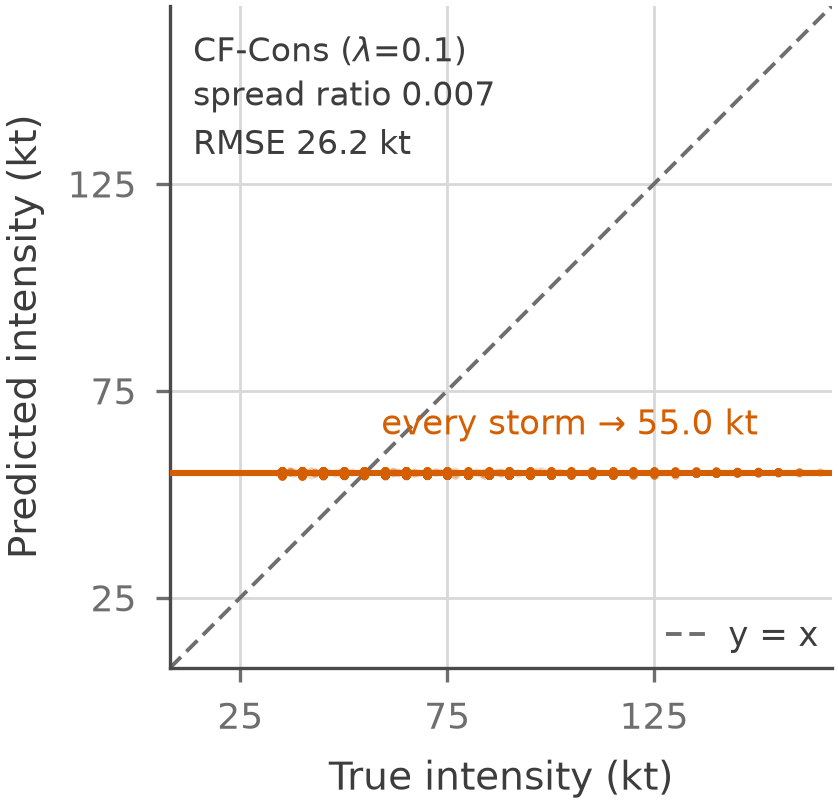}
  \caption{What a collapsed run looks like: an unnormalised paired-consistency
  run at $\lambda = 0.1$ answers about 55\,kt for every storm, at a
  cross-sensor gap of 0.09\,kt. Any invariance metric read without a spread
  screen ranks this run first.}
  \label{fig:s5}
\end{figure}

Figure~\ref{fig:examples} shows the premise directly on four near-coincident
pairs from the clean archive. The examples are drawn subject to both models
predicting within 10\,kt of best track and within 5\,kt of each other, so the
panel compares consistency at matched accuracy; filtering on a small gap alone
would preferentially surface frames where a model had collapsed toward the mean,
which is the failure mode Appendix~\ref{app:collapse} describes. The strongest
case is a 155\,kt west Pacific storm on 1998-10-13, observed simultaneously,
where GMS-5 at 26$^\circ$ view-zenith shows a crisp eye and MET-5 at 72$^\circ$ a
shapeless mass: ERM gives 157 and 142\,kt, the paired criterion 150 and 151\,kt.
Across the near-coincident population the paired criterion has the smaller gap on
65\% of pairs and is the more accurate of the two on 52\% (mean absolute error
10.61 against 10.77\,kt), so on this population the reliability gain carries no
accuracy cost, although it does over the full test set
(Table~\ref{tab:main}). Figure~\ref{fig:s5} shows the opposite case, a run that
achieves a near-perfect gap by collapsing.

\section{Reproducibility and data availability}
\label{app:repro}

Results are logged append-only, one row per run with full configuration and about
50 metrics, identified by configuration hash. The test suite carries a
regression test for every bug found during development. Eight of those bugs were
substantive, several of which would have silently
corrupted results, including an adversarial penalty that returned negative
cross-entropy and so double-reversed the gradient reversal, a bootstrap
confidence interval that resampled a different statistic than the point estimate,
degradation noise redrawn on each access so that two evaluation passes saw
different images, and a permutation null that used different storm splits than
the observed statistic. Two data-handling issues are worth recording for anyone
reproducing this work: in ADT-HURSAT the land flag is coded 2 rather
than 0, so filtering on equality with 0 empties the dataset, and the time field is
the HHMMSS of the actual observation, so exact-timestamp grouping never matches.

The pair index is a single CSV covering 10{,}048 pairs over 687
storms, with columns for storm ID, nominal time, both satellites, both viewing
zenith angles, both observation times, $\Delta t$ in minutes, best-track wind,
basin, both generations and pair type. The $\Delta t$ column reproduces the near-coincident
population directly, a pair-type column flags cross-satellite, dual-processed
and duplicate pairs, and the satellite and angle columns reproduce the
sensor-pair and viewing-geometry breakdowns of Appendix~\ref{app:bias}, so the
headline evaluation can be rebuilt from the index without access to the
imagery. The index is available from the authors on request.

\end{document}